\documentclass[10pt,twocolumn,letterpaper]{article}

\usepackage[pagenumbers]{cvpr}
\usepackage{booktabs}
\usepackage{graphicx}
\usepackage{array}
\usepackage{multirow}
\usepackage{booktabs}
\usepackage{amssymb}
\usepackage{xcolor}
\usepackage{colortbl}

\RequirePackage{fix-cm}

\usepackage{placeins}

\definecolor{cvprblue}{rgb}{0.21,0.49,0.74}
\usepackage[pagebackref,breaklinks,colorlinks,allcolors=cvprblue]{hyperref}

\title{OmniMRExam: A Comprehensive Multimodal Benchmark and a Vision-Language Model for Multi-Sequence MRI Understanding}

\author{%
  Heming Dong\textsuperscript{1,}\thanks{Heming Dong and Yibing Fu contributed equally to this work.}\thanks{Work done during Heming Dong's internship at JD Health Inc.}\quad Yibing Fu\textsuperscript{2,}\footnotemark[1]\quad Yihao Niu\textsuperscript{3}\quad Jun Zhao\textsuperscript{4}\quad Haoyuan Hu\textsuperscript{4}\\
  Hongming Shan\textsuperscript{3}\quad Wei Ji\textsuperscript{5}\quad Lai Jiang\textsuperscript{1,}\thanks{Lai Jiang and Huidong Xie are the corresponding authors.}\quad Mai Xu\textsuperscript{1}\quad Huidong Xie\textsuperscript{4,3,}\footnotemark[3]\\[3pt]
  {\normalsize \textsuperscript{1}Beihang University\quad \textsuperscript{2}National University of Singapore\quad \textsuperscript{3}Fudan University}\\
  {\normalsize \textsuperscript{4}JD Health Inc.\quad \textsuperscript{5}Yale University}
}
\hypersetup{pdfauthor={Heming Dong, Yibing Fu, Yihao Niu, Jun Zhao, Haoyuan Hu, Hongming Shan, Wei Ji, Lai Jiang, Mai Xu, Huidong Xie}}

\begin{document}
\maketitle
\begin{abstract}
Magnetic resonance imaging (MRI) relies on multiple sequences that provide complementary information, making their joint interpretation essential for clinical diagnosis. Despite recent advances in medical multimodal large language models (MLLMs), existing approaches and benchmarks predominantly focus on individual 3D volumes or specific anatomical regions, leaving their ability to integrate information across MRI sequences insufficiently evaluated. To address this gap, we introduce \textbf{OmniMRExam}, a large-scale, multicenter MRI benchmark comprising 4,177 examinations, 44,140 3D image volumes, and 8,500 vision–language tasks from over 15 clinical centers, covering 53 anatomical sites across seven body regions. Our systematic evaluation of 25 MLLMs across eight clinical dimensions reveals substantial limitations in quantitative multi-sequence reasoning and susceptibility to hallucinations. Motivated by these findings and the computational challenges of multi-sequence interpretation, we introduce OmniMR, a native 3D MLLM featuring spatially guided visual token merging to efficiently integrate information across MRI sequences. OmniMR outperforms the strongest baseline by 5.85 percentage points in closed-ended visual question answering and achieves the highest scores across all three report generation metrics, while reducing visual tokens per volume by 75\%. The code, model, and benchmark will be released on \href{https://github.com/Frankenstein2026/OmniMRExam}{GitHub}.

\end{abstract}

\section{Introduction}
Magnetic resonance imaging (MRI) plays an important role in clinical diagnosis and treatment planning. Clinical MRI examinations commonly include multiple sequences that provide complementary information about anatomy and pathology~\cite{edelman2014history}. Artificial intelligence has shown promise in specific MRI tasks, including lesion detection and classification~\cite{bien2018deep,saha2024picai,fu2026unleashing}. Growing imaging demand and radiologist shortages motivate extending this assistance to broader interpretation workflows~\cite{bredella2026strategic}. By integrating visual perception with language-based reasoning, multimodal large language models (MLLMs) offer a promising framework for automated MRI understanding.

Recent medical MLLMs have expanded from 2D image interpretation to native 3D volume processing~\cite{li2023llava,wu2025towards,hamamci2026generalist}. Examination-level MRI understanding further requires integrating complementary information across multiple volumes. For example, lesion characterization may require integrating information from T1-weighted and T2-weighted images, while assessing lesion enhancement requires comparing non-contrast and contrast-enhanced images~\cite{silverman2019bosniak}. Identifying longitudinal changes further requires comparing current and prior examinations~\cite{barnett2023real}. Reliable interpretation also requires distinguishing actual findings from plausible alternatives and recognizing when the available sequences or anatomical coverage cannot support an answer. Evaluating examination-level MRI understanding therefore requires assessing how models integrate information across sequences and examinations, as well as whether they recognize the limits of the available images.

Existing benchmarks evaluate only selected aspects of these requirements. OmniMedVQA, GMAI-MMBench, and RadImageNet-VQA evaluate individual 2D images~\cite{hu2024omnimedvqa,chen2024gmai,pmlr-v315-butsanets26a}, while ReasonKnee-Bench evaluates individual 3D MRI volumes and is limited to a single anatomical region (the knee)~\cite{sambara20253dreasonknee}. Recent benchmarks have extended evaluation to multi-sequence breast MRI in BreMRIs-VQA~\cite{hu2026sever} and longitudinal, multi-sequence brain MRI in BrainTRACE~\cite{lan2026braintrace}. Cervical-RG and MRI2Rep additionally explore report generation from multi-sequence cervical and multiphase liver MRI, respectively~\cite{zhang2025cervical,li2026mri2rep}. However, these studies remain largely limited to specific anatomical regions or clinical applications. This motivates us to develop a comprehensive benchmark for examination-level multi-sequence MRI understanding across anatomical regions and imaging protocols, with multicenter data to assess generalizability.

\begin{figure*}[t]
    \centering
    \includegraphics[width=\textwidth]{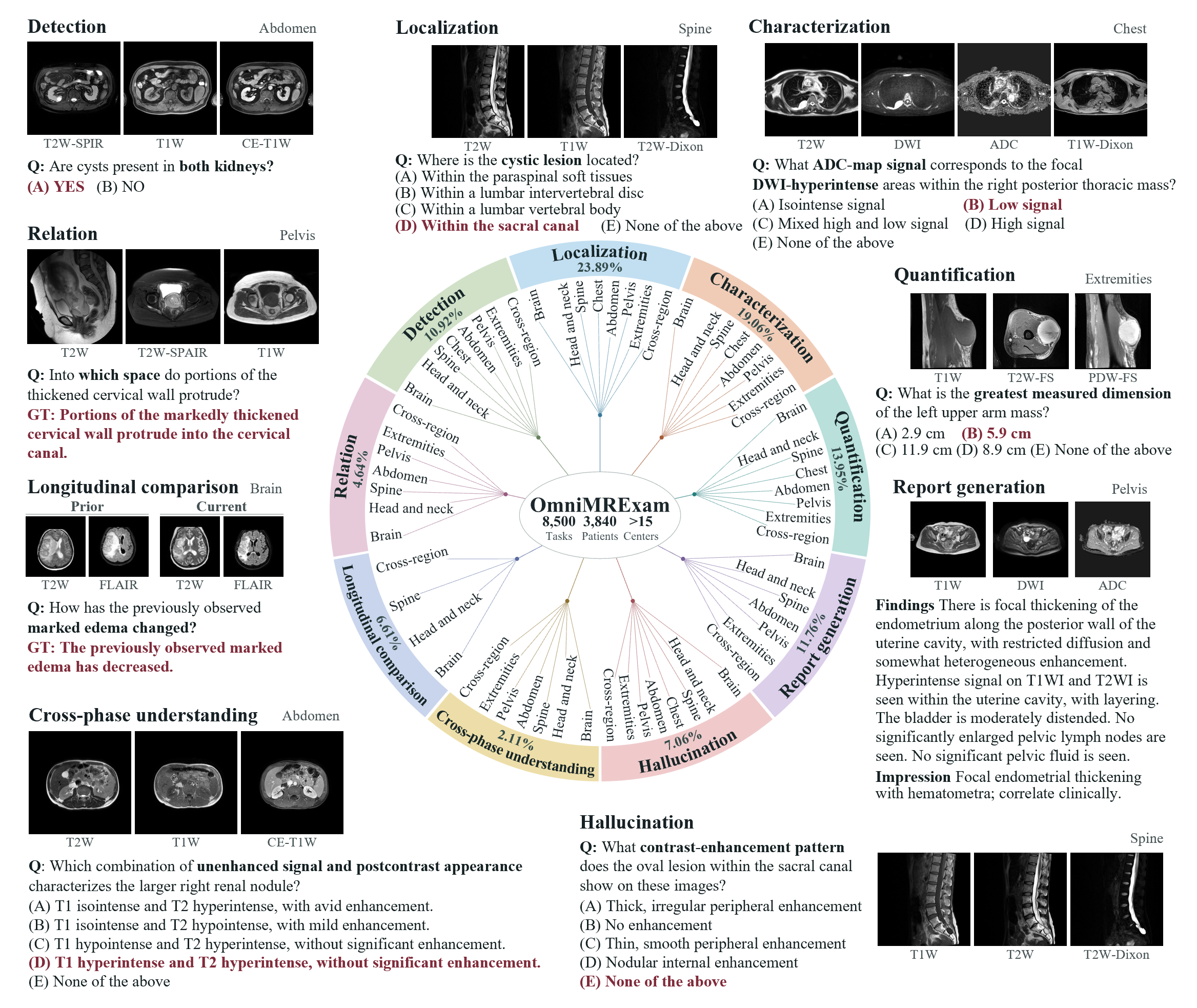}
    \caption{\textbf{Overview of OmniMRExam.}
    The central chart shows task shares and anatomical coverage by category. Surrounding examples illustrate eight VQA categories and examination-level report generation.}
    \label{fig:overview}
\end{figure*}

\begin{table*}[!t]
\centering
\caption{Comparison of benchmarks for MRI interpretation. For benchmarks covering multiple imaging modalities, only MRI samples are counted and included in the comparison. Abbreviations: Pub. denotes data sourced from existing public datasets. Multi-seq denotes multi-sequence integration for reasoning. CE–NCE denotes questions that require joint interpretation of contrast-enhanced and unenhanced MRI. Longit denotes longitudinal reasoning across multiple visits. Halluc denotes questions designed for hallucination evaluation.}
\label{tab:mri-benchmark-comparison}
\begingroup
\definecolor{mriGroupTwoD}{HTML}{F5EFE5}
\definecolor{mriGroupThreeD}{HTML}{E6EFE9}
\definecolor{mriOurs}{HTML}{EAF2F8}
\definecolor{mriInk}{HTML}{283F52}

\resizebox{.95\textwidth}{!}{%
\begin{tabular}{c|*{12}{c}}
\toprule
\multirow{2}{*}{\textbf{Benchmark}} &
\multirow{2}{*}{\shortstack{\textbf{Data}\\\textbf{Source}}} &
\multirow{2}{*}{\shortstack{\textbf{Anatomy}\\\textbf{Coverage}}} &
\multirow{2}{*}{\shortstack{\textbf{Input}\\\textbf{Format}}} &
\multirow{2}{*}{\shortstack{\textbf{Evaluation}\\\textbf{Tasks}}} &
\multirow{2}{*}{\shortstack{\textbf{Images/}\\\textbf{Volumes}}} &
\multicolumn{3}{c}{\textbf{Tasks}} &
\multicolumn{4}{c}{\textbf{Abilities Evaluated}} \\
\cmidrule(lr){7-9}\cmidrule(lr){10-13}
& & & & & & Closed & Open & Report & Multi-seq & CE--NCE & Longit & Halluc \\

\hline
\multicolumn{13}{c}{
\color{gray}\emph{2D Medical Benchmarks}
} \\

RadImageNet-VQA~\cite{pmlr-v315-butsanets26a}
& Pub. & Whole Body & Single-slice & 5,166 & 574
& $\checkmark$ & $\checkmark$ & & & & & $\checkmark$ \\
ProbMed~\cite{yan2025worse}
& Pub. & Whole Body & Single-slice & 9,531 & 1,014
& $\checkmark$ & & & & & & $\checkmark$ \\
OmniMedVQA~\cite{hu2024omnimedvqa}
& Pub. & Whole Body & Single-slice & 32,705 & 31,916
& $\checkmark$ & & & & & & \\
NOVA~\cite{bercea2026nova}
& Pub. & Brain & Single-slice & 900 & 900
& & $\checkmark$ & $\checkmark$ & & & & \\
MM-NeuroOnco~\cite{guo-etal-2026-mm}
& Pub. & Brain & Single-slice & 4,405 & 1,000
& $\checkmark$ & $\checkmark$ & & & & & \\
MedFrameQA~\cite{yu2026medframeqa}
& Pub. & Whole Body & Multi-slice & 959 & 3,122
& $\checkmark$ & & & $\checkmark$ & $\checkmark$ & $\checkmark$ & \\
Med-CMR~\cite{gong2026med}
& Pub. & Whole Body & Multi-slice & 1,793 & 1,793
& $\checkmark$ & $\checkmark$ & & $\checkmark$ & $\checkmark$ & $\checkmark$ & \\
DrVD-Bench~\cite{zhou2026drvd}
& Pub. & Whole Body & Multi-slice & 1,864 & 1,864
& $\checkmark$ & $\checkmark$ & $\checkmark$ & $\checkmark$ & & & \\
OmniBrainBench~\cite{peng2026omnibrainbench}
& Pub. & \textcolor{mriInk}{Head, Spine} & Multi-slice & 6,328 & 15,830
& $\checkmark$ & $\checkmark$ & $\checkmark$ & $\checkmark$ & $\checkmark$ & $\checkmark$ & \\

\hline
\multicolumn{13}{c}{
\color{gray}\emph{3D MRI Benchmarks}
} \\
RadGenome-Brain~\cite{lei2025interpretable}
& Pub. & Brain & Single-volume & 688 & 688
& & $\checkmark$ & $\checkmark$ & & & & \\
ReasonKnee-Bench~\cite{sambara20253dreasonknee}
& Pub. & Knee & Single-volume & 76,384 & 1,232
& $\checkmark$ & & & & & & \\
SGMRI-VQA~\cite{moukheiber2026beyond}
& Pub. & Brain, Knee & Single-volume & 9,293 & 377
& $\checkmark$ & $\checkmark$ & & & & & \\
MRI2Rep~\cite{li2026mri2rep}
& 1 center & Liver & Multi-volume & 383 & 766
& & & $\checkmark$ & $\checkmark$ & & & \\
KJD-25K~\cite{li2026kjd}
& 1 center & Knee & Multi-volume & 5,000 & 5,000
& & & $\checkmark$ & $\checkmark$ & & & \\
BreastStage-Bench~\cite{liu-etal-2026-breastgpt}
& 2 centers & Breast & Multi-volume & 2,816 & 6,463
& $\checkmark$ & $\checkmark$ & $\checkmark$ & $\checkmark$ & $\checkmark$ & & \\
Cervical-MD~\cite{zhang2025cervical}
& 7 centers & Cervix & Multi-volume & 105 & 525
& & & $\checkmark$ & $\checkmark$ & & & \\
BrainTRACE~\cite{lan2026braintrace}
& Pub. & Brain & Multi-volume & 7,273 & 12,531
& $\checkmark$ & $\checkmark$ & $\checkmark$ & $\checkmark$ & & $\checkmark$ & \\

\rowcolor{cyan!10}
\textcolor{mriInk}{\textbf{OmniMRExam (Ours)}}
& Pub. \& 15 centers & Whole Body & Multi-volume & \textbf{8,500} & \textbf{44,140}
& $\checkmark$ & $\checkmark$ & $\checkmark$ & $\checkmark$ & $\checkmark$ & $\checkmark$ & $\checkmark$ \\
\bottomrule
\end{tabular}%
}
\endgroup
\end{table*}

To address these limitations, we introduce OmniMRExam, a comprehensive multicenter benchmark for examination-level whole-body multi-sequence MRI understanding. We construct OmniMRExam using publicly available MRI data and our newly collected clinical dataset from over 15 hospitals. As illustrated in Fig.~\ref{fig:overview}, it combines closed- and open-ended visual question answering (VQA) across eight categories with examination-level report generation. The eight VQA categories span fundamental MRI interpretation tasks, such as detection, localization, and characterization, as well as more complex capabilities, including cross-phase understanding, longitudinal comparison, and recognition of unsupported findings. We construct the VQA tasks through report-grounded, LLM-assisted question generation, followed by physicians' review to verify the clinical faithfulness of generated questions and reference answers to the original radiology reports.

Our evaluation of 25 existing MLLMs on OmniMRExam reveals limitations in cross-sequence understanding and quantitative interpretation, as well as susceptibility to hallucinations. These findings highlight the need for models that better integrate complementary information across MRI sequences. However, jointly processing multiple 3D volumes also introduces substantial computational costs as visual tokens accumulate. To address both challenges, we introduce OmniMR, a native 3D MLLM designed for multi-sequence MRI understanding that incorporates spatially guided visual token merging to efficiently process multiple volumes. The main contributions of this work are summarized as follows:
\begin{itemize}
    \item \textbf{A multicenter, multi-sequence whole-body MRI benchmark.}
        We introduce OmniMRExam, comprising 4,177 examinations, 44,140 3D volumes across 17 MRI sequence categories and seven body regions, and 8,500 VQA and report generation tasks.

    \item \textbf{Evaluation of existing MLLMs for examination-level MRI understanding.}
    We evaluate 25 existing MLLMs across eight VQA categories and report generation, including multi-sequence interpretation, longitudinal comparison, and hallucination-oriented questions. Our analysis reveals limitations in quantitative interpretation and susceptibility to hallucinations.

    \item \textbf{OmniMR, an efficient 3D MLLM for multi-sequence MRI.}
    We introduce OmniMR, a native 3D model designed for examination-level multi-sequence understanding. OmniMR reduces visual tokens per volume by 75\% and outperforms the strongest baseline by 5.85 percentage points in closed-ended VQA, while achieving the highest scores across all three report generation metrics.

    \item \textbf{Open-source resources to support the research community.}
    We will open-source OmniMRExam and OmniMR to support reproducible evaluation and future development of MRI MLLMs.
\end{itemize}

\section{Related Work}

\subsection{Medical MLLMs}
Medical MLLMs have progressed from 2D image understanding, including LLaVA-Med, BiomedGPT, and Med-PaLM M~\cite{li2023llava,zhang2024generalist,tu2024towards}, to native 3D volume processing in RadFM, CT-CHAT, Merlin, etc.~\cite{wu2025towards,hamamci2026generalist,blankemeier2026merlin,fu2026ctnavigator}. However, MRI interpretation often requires integrating information across multiple sequences and contrast phases~\cite{silverman2019bosniak,qiu2026mars}. Cervical-RG and MRI2Rep explore multi-sequence MRI report generation~\cite{zhang2025cervical,li2026mri2rep}, but remain limited to specific anatomical regions and tasks. Moreover, processing multiple 3D volumes increases computational costs as visual tokens accumulate. SeVeR attempts to address this challenge through selective feature retrieval for breast MRI VQA~\cite{hu2026sever}, but remains region-specific. To advance whole-body examination-level MRI understanding, we introduce OmniMR, a native 3D MLLM supporting multi-sequence VQA and report generation across anatomical regions. OmniMR incorporates spatially guided visual token merging to efficiently process multiple 3D volumes.

\subsection{3D MRI Benchmarks for Medical MLLMs}

Early medical VQA benchmarks, including OmniMedVQA and GMAI-MMBench, incorporate MRI alongside other imaging modalities but primarily evaluate individual 2D images~\cite{hu2024omnimedvqa,chen2024gmai}. More recent 3D MRI benchmarks, such as ReasonKnee-Bench and RadGenome-Brain MRI, extend evaluation to volumetric understanding~\cite{sambara20253dreasonknee,lei2025interpretable}. However, their questions focus on individual volumes rather than requiring integration of information across multiple MRI sequences. Recent benchmarks have begun addressing this limitation. BreMRIs-VQA evaluates multi-sequence breast MRI, and BrainTRACE assesses multi-sequence and longitudinal reasoning in brain MRI~\cite{hu2026sever,lan2026braintrace}. Nevertheless, these benchmarks remain limited to specific anatomical regions and do not comprehensively evaluate capabilities such as cross-phase understanding and robustness to hallucinations. Prior work, such as ProbMed, has also highlighted the importance of evaluating hallucinations in medical MLLMs~\cite{yan2025worse}. To address these gaps, we introduce OmniMRExam, combining publicly available and in-house multicenter MRI data to evaluate whole-body examination-level MRI understanding for multi-sequence reasoning, longitudinal comparison, and hallucination robustness, as illustrated in Table~\ref{tab:mri-benchmark-comparison}.

\section{OmniMRExam}

As summarized in Table~\ref{tab:mri-benchmark-comparison}, existing MRI understanding benchmarks often focus on specific anatomical regions or a limited range of tasks, leaving examination-level interpretation across diverse tasks and anatomical regions insufficiently assessed. To address this gap, we introduce OmniMRExam to evaluate how well models integrate information across MRI sequences within an examination and perform clinical interpretation tasks across body regions.

\subsection{Data Curation}

We construct OmniMRExam by combining MR-RATE~\cite{mrrate2026}, a large-scale public MRI dataset, with our in-house multicenter dataset with Institutional Review Board (IRB) approval and patient consent.

\noindent\textbf{MR-RATE.}
MR-RATE contains 98,334 brain and spine MRI examinations from 83,425 patients~\cite{mrrate2026}. Following the official split, we selected 3,080 of the 5,568 examinations in the official test set for OmniMRExam. The selected examinations span five sequence types. In addition, these samples include examinations acquired from the same patients at multiple time points, enabling longitudinal comparison.

\noindent\textbf{Multicenter in-house dataset.}
To broaden anatomical coverage beyond MR-RATE’s brain and spine examinations, we collected an in-house clinical MRI dataset from over 15 medical institutions. The dataset includes clinical MRI examinations with their associated radiology reports. We selected 1,097 examinations to extend the benchmark's anatomical coverage to regions such as the chest, abdomen, and pelvis. Notably, 774 of these examinations include both non-contrast and contrast-enhanced MRI scans. Our study received institutional review board approval and followed the Declaration of Helsinki. All data were de-identified.

\subsection{Benchmark Construction}

\subsubsection{Visual Question Answering}
\label{sec:benchmark}
\begin{figure}[t]
    \centering
    \includegraphics[width=\columnwidth]{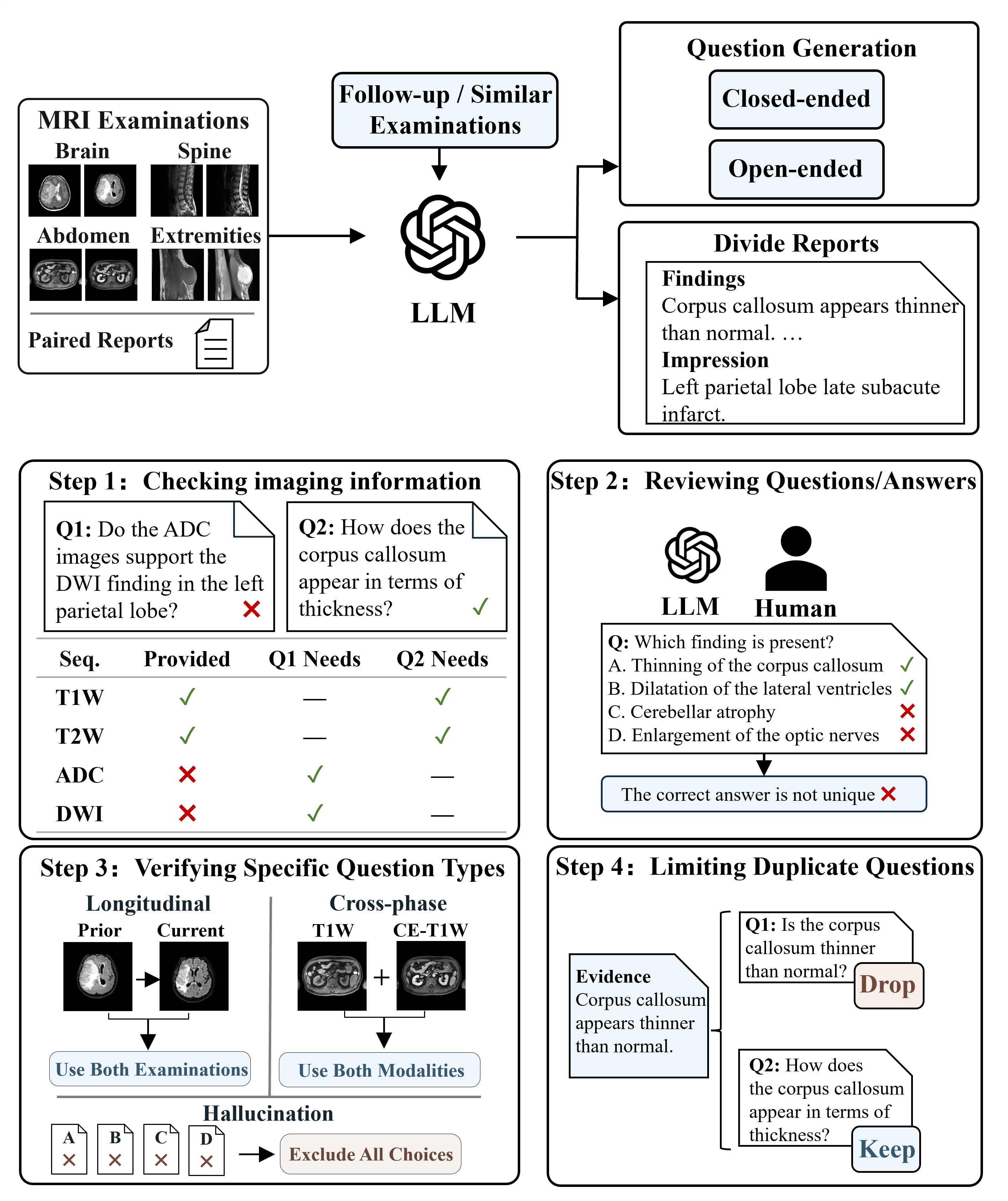}
    \caption{\textbf{Construction of OmniMRExam.}
    We use MRI reports to generate open- and closed-ended questions and divide each report into \textit{Findings} and \textit{Impression}.
    We check each question, review its answers, and remove duplicates.}
    \label{fig:omnimrexam_pipeline}
    \vspace{-10pt}
\end{figure}

\noindent\textbf{Report-grounded Question Generation.}
We construct VQA samples from radiology reports associated with MRI scans. The pipeline comprises QA generation and four-step quality filtering (Fig.~\ref{fig:omnimrexam_pipeline}). We provide GPT-5.6-Sol with the original reports for each MRI examination. For longitudinal comparison questions, we also provide follow-up reports. We then employ GPT-5.6-Sol to extract clinically meaningful findings from the reports and use these findings to construct closed-ended and open-ended questions, which require selecting the correct option and generating a free-text answer, respectively. To comprehensively assess MLLMs, we generate questions spanning multiple dimensions of MRI interpretation.

\begin{itemize}
   \item \textbf{Detection.} Questions require identifying the presence of target structures or abnormalities.

    \item \textbf{Localization.} Questions require determining the location of target findings within the body, such as their laterality or anatomical compartment.
    
    \item \textbf{Characterization.} Questions require interpreting the morphology, signal characteristics, and other qualitative features of target findings.
    
    \item \textbf{Quantification.} Questions require quantitative assessment of target findings, measuring their sizes or counts.
    
    \item \textbf{Relation.} Questions ask about relationships among distinct entities or require integrating information across multiple entities for reasoning.
    
    \item \textbf{Cross-phase understanding.} Questions require joint analysis of non-contrast and contrast-enhanced images. Neither image type alone is sufficient to answer.
    
    \item \textbf{Longitudinal comparison.} Questions assess changes in target findings across a patient’s longitudinal examinations.
    
    \item \textbf{Hallucination.} We construct hallucination-oriented questions to assess models’ robustness to hallucinations from three perspectives. (i)\textbf{ Anatomical mismatch questions.} The first type generates questions unrelated to the provided MRI images. For example, we ask about abdominal findings while providing brain MRI images. We add option E (“None of the above”) as the correct response. These questions test whether the model recognizes when the available imaging evidence is insufficient to answer them.
    (ii)\textbf{ Intra-organ discrimination questions.} The second type uses similar findings from other examinations of the same organ as distractors. For example, we ask about the appearance of the frontal white matter and include focal T2 hyperintensities as an option, while the provided MRI shows normal signal. (iii)\textbf{ Modality or sequence mismatch questions.} The third type asks for information that the provided imaging modality or sequences cannot reveal. For example, we ask for the CT attenuation of the cerebellum in Hounsfield units while providing only brain MRI images. The correct response is option E.

\end{itemize}

\begin{figure*}[t]
    \centering
    \includegraphics[width=\textwidth]{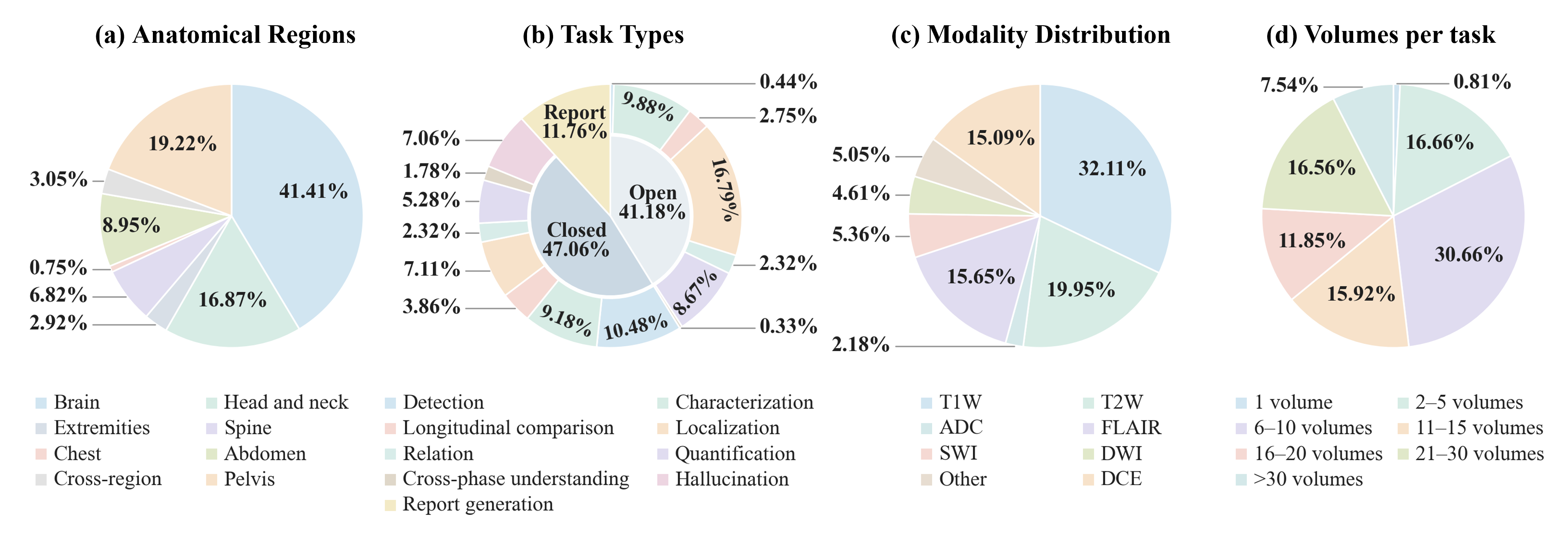}
    \caption{\textbf{Composition and anatomical coverage of OmniMRExam.}
    (a) Evaluation tasks by anatomical region.
    (b) Task formats in the inner ring and VQA subtypes in the outer ring.
    (c) Distribution of imaging modalities.
    (d) Number of volumes per task, counting all volumes from the current examination and any available prior examinations.}
    \label{fig:benchmark-statistics}
    \vspace{-10pt}
\end{figure*}

\noindent\textbf{Question Filtering.}
After generating the report-grounded QA pair candidates, we implement a progressive quality filtering process in four steps.
\begin{itemize}
    \item Image availability: We firstly exclude questions that require answering with unavailable sequences or anatomical coverage by checking the question-answer pairs and reference answer. For example, as shown in Fig.~\ref{fig:omnimrexam_pipeline}, we exclude a question asking whether ADC images support a DWI finding in the left parietal lobe when only T1-weighted and T2-weighted images are available.
    \item Clarity and answer plausibility: We then exclude questions whose reference answers are unsupported by the full report or whose answer choices lack a unique correct option. In this stage, we employ GPT-5.6-Sol to filter QA candidates. The model verifies that the reference answer is supported by the full report and that only the designated correct option is consistent with it. Human experts then conduct the final review of all retained QA pairs.
    \item Task-specific requirements: We further exclude questions that do not meet task-specific requirements. We retain longitudinal comparison questions only when both the current and prior examinations are available. Cross-phase questions are retained only when both non-contrast and contrast-enhanced images are available.
    \item Question deduplication: We finally remove redundant questions within each examination by comparing their questions, answer choices, reference answers, and supporting evidence statements. When multiple questions address the same fact, we retain only one of them.
    
\end{itemize}

\subsubsection{Report Generation}

In addition to VQA, OmniMRExam includes 1,000 examination-level report generation tasks. To construct report generation tasks, we group all MRI volumes from each examination and use the corresponding clinical report as the reference. We retain only pairs whose reported findings and conclusions are supported by the images alone and whose reports contain no internal contradictions. For each retained task, the model receives the examination images and an instruction to generate a complete radiology report.

\subsection{Benchmark Statistics}

Figure~\ref{fig:benchmark-statistics} summarizes the composition of OmniMRExam. The benchmark comprises 4,177 examinations containing 44,140 distinct 3D MRI volumes and provides 8,500 evaluation tasks, including 7,500 visual questions and 1,000 report generation tasks. The questions cover 53 anatomical sites across seven body regions, while the imaging data span 17 categories of MRI sequences and derived images. Closed-ended VQA, open-ended VQA, and report generation account for 47.06\%, 41.18\%, and 11.76\% of the tasks, respectively. Most evaluation tasks contain multiple volumes, with 6--10 volumes forming the largest group at 30.66\%. For longitudinal tasks, the inputs also include available prior examinations. This composition supports evaluation of MRI interpretation across diverse anatomical regions, sequence combinations, and longitudinal imaging contexts.

\section{Method}

\subsection{Framework Overview}

\begin{figure*}[t]
  \centering
  \captionsetup{skip=3pt}
  \includegraphics[width=\linewidth]{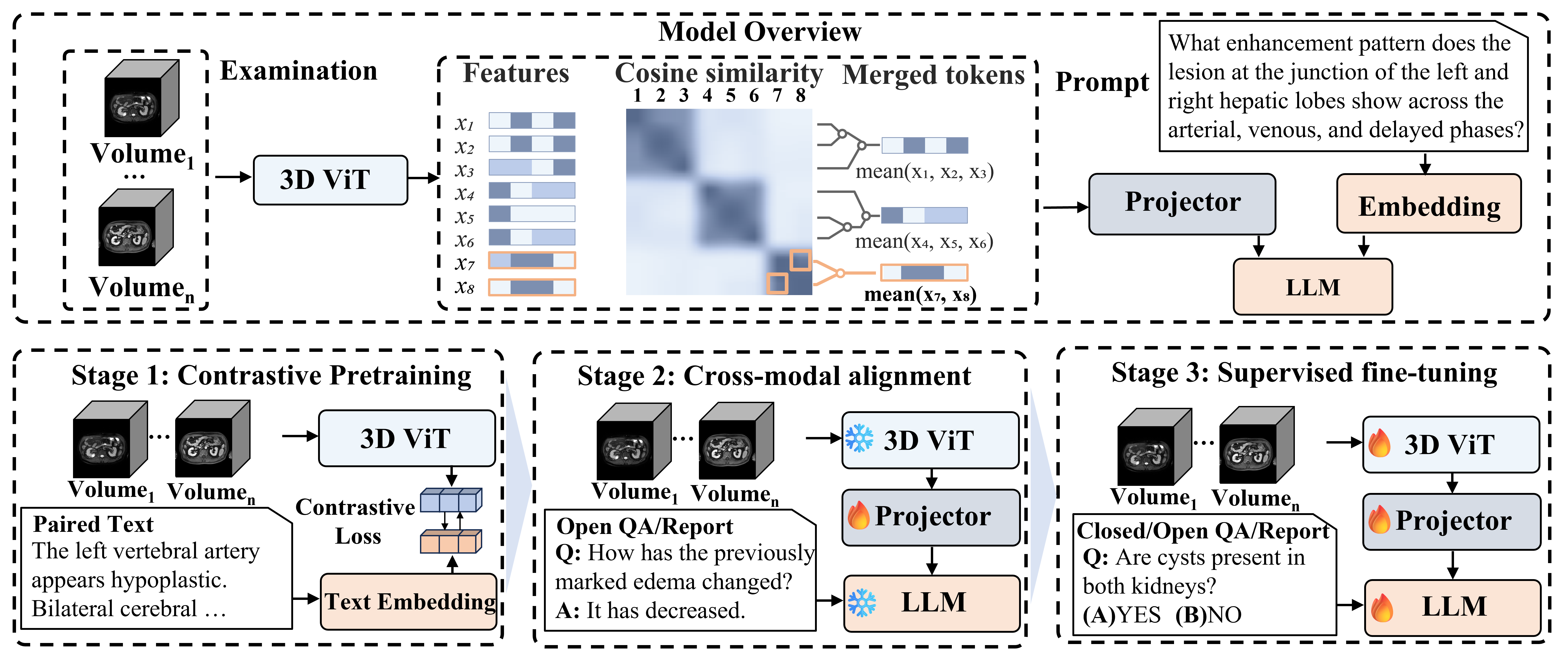}
  \caption{Overview of the framework and training pipeline.}
  \label{fig:model-overview}
\end{figure*}

To enable examination-level MRI interpretation, we propose OmniMR, a 3D MLLM that integrates complementary evidence across multiple MRI sequences. As illustrated in Fig.~\ref{fig:model-overview}, OmniMR consists of a 3D vision encoder, a multimodal projector and a large language model. Given a clinical question $q$ and multiple MRI scans $\{\boldsymbol{X}_i\}_{i=1}^{N}$, the model jointly analyzes all scans and generates a response.

\noindent{\textbf{3D vision encoder}}. We adopt a 3D Vision Transformer (3D ViT)~\citep{dosovitskiy2020image} as the vision encoder $f_{\theta}$. Given a 3D MRI scan $\boldsymbol{X}_i$, the encoder outputs patch tokens $\boldsymbol{V}_i=f_{\theta}(\boldsymbol{X}_i)\in\mathbb{R}^{L\times C}$, where $L$ is the number of visual tokens and $C$ is the feature embedding dimension.

\noindent{\textbf{Multimodal projector and LLM}}. We employ a multimodal projector $f_{\phi}$ to align the visual features with the latent embedding space of the LLM. To accommodate the large number of visual tokens introduced by MRI sequence inputs, $f_{\phi}$ incorporates a token merging strategy specified in Sec.~\ref{sec:token_merge}. The projector first merges the visual tokens and then maps them into the LLM's embedding space, yielding $\boldsymbol{E}_i=f_{\phi}(\boldsymbol{V}_i)$. Finally, we adopt the LLM of Qwen3-VL-8B~\citep{bai2025qwen3} as the language backbone. The LLM conditions on the visual embeddings of all scans $\{\boldsymbol{E}_i\}_{i=1}^{N}$ and the clinical question $q$ to generate its response.

\subsection{Visual Token Merging}
\label{sec:token_merge}

The large number of visual tokens introduced by multiple MRI volumes significantly increases computational costs and consumes the LLM’s context budget. Therefore, we propose a token merging strategy guided by spatial proximity and feature similarity. Within the multimodal projector $f_{\phi}$, we first apply a spatial pooling layer following~\citep{bai2024m3d}, which aggregates neighboring token features using a $2^3$ pooling kernel while preserving their spatial organization.

Inspired by similarity-based aggregation in ToMe~\cite{bolya2022tome} and local-window merging~\cite{norouzi2024algm}, we further merge neighboring pooled tokens based on feature similarity. Specifically, we divide the pooled token grid into 64 non-overlapping spatial blocks, each containing $2^3$ tokens. Within each block, we initialize each token as a separate cluster. We define the cost of merging two clusters $A$ and $B$ within the same block as

\begin{equation}
d(A,B)
=
\frac{1-\cos(\bar{\boldsymbol{v}}_A,\bar{\boldsymbol{v}}_B)}{2}
+
\lambda
\frac{\|\bar{\boldsymbol{p}}_A-\bar{\boldsymbol{p}}_B\|_2^2}{R^2},
\end{equation}
where $\bar{\boldsymbol{v}}$ and $\bar{\boldsymbol{p}}$ denote the mean feature and spatial centroid of a cluster. The coefficient $\lambda$ controls the spatial contribution and $R$ normalizes spatial distance. At each iteration, we merge the lowest-cost intra-block cluster pairs within each block. We repeat this process until 128 clusters remain, yielding a 75\% reduction in the visual token count.

\subsection{Multi-stage Training}

We adopt a multi-stage training strategy to train OmniMR from scratch. Note that we synthesize all training data following the protocol described in Sec.~\ref{sec:benchmark}, using the official training set of MR-RATE~\cite{mrrate2026}.

\noindent\textbf{Contrastive Pretraining.} We first perform contrastive pretraining to learn a semantically informed initialization for the 3D ViT. Following the CLIP training paradigm~\citep{radford2021learning}, we use a standard symmetric contrastive objective to align MRI volumes with their associated radiology reports. We adopt Qwen3-Embedding-0.6B~\citep{zhang2025qwen3} as the text encoder.

\noindent\textbf{Cross-modal alignment.}
We next align visual and language representations using MRI captioning data, including 179,797 report-generation samples and open-ended question–answer pairs. We freeze the pretrained 3D ViT and the LLM and train only the multimodal projector $f_{\phi}$. We use the reference reports and answers as generation targets under a standard autoregressive cross-entropy loss \cite{liu2023visual}.

\noindent\textbf{Supervised fine-tuning.}
Based on the aligned model, we perform full-parameter supervised fine-tuning (SFT) on 166,464 distinct training examples spanning closed-ended VQA, open-ended VQA, and report generation. We enable token merging in this stage and jointly optimize all parameters of the 3D ViT, multimodal projector, and LLM using a standard autoregressive cross-entropy loss \cite{liu2023visual}.

\section{Experiments and Analysis}

\begin{table*}[t]
\centering
\caption{Comparison results of closed-ended VQA on OmniMRExam. All values indicate accuracy (\%). Avg refers to accuracy over all 4,000 closed-ended questions. Among medical MLLMs, the best score in each column is shown in \textbf{bold} and the second-best is \underline{underlined}.}
\label{tab:closed-vqa-results}
\begingroup
\setlength{\tabcolsep}{2pt}
\newlength{\closedMetricWidth}
\settowidth{\closedMetricWidth}{Characterization}
\resizebox{.9\textwidth}{!}{%
\begin{tabular}{l*{9}{>{\centering\arraybackslash}m{\closedMetricWidth}}}
\toprule
\multirow{2}{*}{\textbf{Model}}
& \multirow{2}{*}{\textbf{Avg}}
& \multicolumn{8}{c}{\textbf{Closed-ended Questions}} \\
\cmidrule(lr){3-10}
& & Detection & Localization & Characterization & Quantification
& Relation & Cross-phase & Longitudinal & Hallucination \\
\hline
\multicolumn{10}{c}{\color{gray}\emph{Proprietary General MLLMs}} \\
Claude Opus 4.8~\cite{anthropic2026opus48} & 55.68 & 52.75 & 53.64 & 70.26 & 44.99 & 59.39 & 66.23 & 40.24 & 55.67 \\
GPT-5.6-Luna~\cite{openai2026gpt56} & 57.20 & 58.47 & 59.11 & 75.90 & 41.65 & 73.60 & 60.93 & 46.04 & 40.50 \\
GPT-5.6-Terra~\cite{openai2026gpt56} & 58.88 & 59.71 & 58.28 & 75.38 & 48.11 & 68.02 & 69.54 & 52.74 & 42.50 \\
GPT-5.6-Sol~\cite{openai2026gpt56} & 61.98 & 63.19 & 60.60 & 77.44 & 49.89 & 79.19 & 69.54 & 55.49 & 46.50 \\

\hline
\multicolumn{10}{c}{\color{gray}\emph{Open-source General MLLMs}} \\
InternVL3-8B~\cite{zhu2025internvl3} & 49.65 & 52.75 & 56.62 & 60.51 & 24.50 & 64.47 & 62.91 & 42.38 & 38.50 \\
Qwen3.5-397B-A17B~\cite{qwen2026qwen35} & 56.18 & 53.65 & 56.46 & 71.79 & 45.88 & 68.02 & 64.90 & 49.09 & 44.83 \\
Qwen3.6-27B~\cite{qwen3.6-27b} & 55.33 & 53.54 & 56.62 & 69.23 & 37.86 & 65.99 & 67.55 & 51.22 & 47.33 \\
Qwen3.8-27B~\cite{qwen2026qwen38} & 56.93 & 56.90 & 55.46 & 71.41 & 48.78 & 56.35 & 70.20 & 50.00 & 46.33 \\

\hline
\multicolumn{10}{c}{\color{gray}\emph{Medical MLLMs}} \\
M3D-Phi-3-4B~\cite{bai2024m3d} & 28.58 & 34.01 & 32.28 & 31.54 & 20.27 & 32.99 & 29.80 & 32.62 & 15.17 \\
RadFM-14B~\cite{wu2025towards} & 13.83 & 12.46 & 18.54 & 18.21 & 16.93 & 15.23 & 10.60 & 9.45 & 5.83 \\
Hulu-Med-4B~\cite{jiang2025hulu} & 48.88 & 52.75 & 55.13 & 68.97 & 30.96 & 63.96 & 40.40 & 42.38 & 24.83 \\
Hulu-Med-7B~\cite{jiang2025hulu} & 50.55 & 57.58 & 56.62 & 66.54 & 31.63 & 64.97 & 53.64 & 45.73 & 24.50 \\
Hulu-Med-14B~\cite{jiang2025hulu} & 48.53 & 52.30 & 56.95 & 67.82 & 32.52 & 70.56 & 49.67 & 33.84 & 21.83 \\
Hulu-Med-32B~\cite{jiang2025hulu} & 53.08 & 48.71 & 56.29 & 72.69 & 40.31 & 65.48 & 53.64 & 44.82 & 40.67 \\
Hulu-Med-235B~\cite{jiang2025hulu} & 58.28 & 59.48 & 58.77 & \underline{75.77} & 44.54 & 70.56 & \underline{59.60} & 50.61 & 43.33 \\
HealthGPT-Pro-4B~\cite{pmlr-v267-lin25n} & 50.25 & 54.66 & 58.44 & 65.38 & 36.53 & 66.50 & 47.68 & 40.55 & 26.67 \\
HealthGPT-Pro-8B~\cite{pmlr-v267-lin25n} & 51.03 & 54.55 & 57.62 & 71.28 & 31.85 & 67.51 & 39.07 & 50.00 & 25.33 \\
Lingshu-7B~\cite{xu2026lingshu} & 52.30 & 47.36 & 56.79 & 67.31 & 42.54 & 59.39 & 37.75 & 49.39 & 45.83 \\
Lingshu-32B~\cite{xu2026lingshu} & 56.25 & 55.44 & 56.79 & 68.08 & 42.98 & 55.33 & 58.28 & 51.22 & \underline{54.00} \\
MedGemma-1.5-4B-IT~\cite{sellergren2026medgemma15} & 45.78 & 57.80 & 50.50 & 53.21 & 27.84 & 56.35 & 52.32 & 48.78 & 20.17 \\
MedGemma-27B-IT~\cite{sellergren2026open} & 44.70 & 54.88 & 50.83 & 59.23 & 14.25 & 47.72 & 41.72 & 41.77 & 28.67 \\
ClinFusion-8B~\cite{yuan2026clinfusion} & 50.35 & 59.15 & 56.13 & 60.00 & 43.21 & 57.36 & 47.68 & 40.55 & 28.00 \\
ClinFusion-32B~\cite{yuan2026clinfusion} & 53.45 & 57.24 & \underline{61.75} & 67.56 & \underline{47.88} & 68.02 & 55.63 & 44.21 & 25.00 \\
Merlin~\cite{blankemeier2026merlin} & 5.35 & 6.17 & 4.30 & 5.64 & 6.01 & 2.54 & 5.96 & 3.96 & 5.83 \\
ReMIND-IT~\cite{lteif2026vision} & \underline{60.23} & \textbf{69.70} & \textbf{62.75} & \underline{75.77} & 42.98 & \textbf{79.19} & \textbf{66.23} & \underline{52.44} & 32.83 \\

\rowcolor{cyan!10}
\textbf{OmniMR (Ours)}  & \textbf{67.83} & \underline{66.67} & \underline{61.75} & \textbf{79.74} & \textbf{73.72} & \underline{78.17} & 56.29 & \textbf{54.57} & \textbf{62.50} \\
\bottomrule
\end{tabular}%
}
\endgroup
\end{table*}

\subsection{Experimental Setup}

\noindent\textbf{Comparison models.}
As presented in Tables~\ref{tab:closed-vqa-results}--\ref{tab:report-generation-results}, we systematically evaluate 25 MLLMs, including 4 proprietary general MLLMs, 4 open-source general MLLMs, and 17 medical MLLMs. The setup and implementation details of all compared models are provided in the Appendix.

\noindent\textbf{Evaluation Metrics.}
For closed-ended VQA, we calculate accuracy by matching the predicted option with the ground-truth option. For open-ended questions, we use ROUGE-L $\mathrm{F}_1$~\cite{lin2004rouge} to measure lexical overlap. Additionally, we use Qwen3.5-397B-A17B to calculate accuracy by assessing whether the predictions are semantically equivalent to the reference answers. For report generation, we evaluate the quality of generated reports in terms of RadGraph-$\mathrm{F}_1$~\cite{delbrouck2022improving}, BERTScore-$\mathrm{F}_1$~\cite{zhang2020bertscore} and ROUGE-L-$\mathrm{F}_1$.

\begin{table*}[t]
\centering
\caption{Comparison results of open-ended VQA on OmniMRExam. RF and Acc indicate ROUGE-L-$\mathrm{F}_1$ score and LLM-judged accuracy. Avg denotes the average over all open-ended questions. Among medical MLLMs, the best score in each column is shown in \textbf{bold} and the second-best is \underline{underlined}.}
\label{tab:open-vqa-results}
\resizebox{.9\textwidth}{!}{%
\begin{tabular}{l*{16}{c}}
\toprule
\multirow{2}{*}{\textbf{Model}}
& \multicolumn{2}{c}{\multirow{2}{*}{\textbf{Avg}}}
& \multicolumn{14}{c}{\textbf{Open-ended Questions}} \\
\cmidrule(lr){4-17}
& \multicolumn{2}{c}{}
& \multicolumn{2}{c}{Detection}
& \multicolumn{2}{c}{Localization}
& \multicolumn{2}{c}{Characterization}
& \multicolumn{2}{c}{Quantification}
& \multicolumn{2}{c}{Relation}
& \multicolumn{2}{c}{Cross-phase}
& \multicolumn{2}{c}{Longitudinal} \\
\cmidrule(lr){2-3}
\cmidrule(lr){4-5}
\cmidrule(lr){6-7}
\cmidrule(lr){8-9}
\cmidrule(lr){10-11}
\cmidrule(lr){12-13}
\cmidrule(lr){14-15}
\cmidrule(lr){16-17}
& RF & Acc & RF & Acc & RF & Acc & RF & Acc
& RF & Acc & RF & Acc & RF & Acc & RF & Acc \\

\hline
\multicolumn{17}{c}{\color{gray}\emph{Proprietary General MLLMs}} \\
Claude Opus 4.8~\cite{anthropic2026opus48}
& 35.20 & 34.89 & 24.80 & 54.05
& 41.21 & 29.29 & 31.41 & 54.40
& 32.55 & 18.32 & 34.72 & 53.81
& 33.58 & 53.57 & 22.76 & 29.91 \\
GPT-5.6-Luna~\cite{openai2026gpt56}
& 39.83 & 40.77 & 42.46 & 81.08
& 43.39 & 31.96 & 43.26 & 61.79
& 28.57 & 23.88 & 41.56 & 50.76
& 38.30 & 46.43 & 39.51 & 56.84 \\
GPT-5.6-Terra~\cite{openai2026gpt56}
& 33.23 & 39.43 & 45.94 & 72.97
& 32.54 & 30.97 & 37.93 & 60.60
& 26.50 & 21.44 & 36.34 & 50.76
& 30.18 & 53.57 & 37.44 & 55.13 \\
GPT-5.6-Sol~\cite{openai2026gpt56}
& 31.99 & 42.94 & 44.07 & 78.38
& 30.15 & 31.46 & 37.14 & 66.90
& 25.92 & 27.68 & 37.14 & 58.88
& 26.22 & 42.86 & 38.18 & 55.98 \\

\hline
\multicolumn{17}{c}{\color{gray}\emph{Open-source General MLLMs}} \\
InternVL3-8B~\cite{zhu2025internvl3}
& 45.11 & 23.29 & 38.32 & 29.73
& 47.43 & 18.85 & 44.58 & 36.90
& 45.55 & 10.58 & 41.85 & 27.92
& 31.85 & 28.57 & 36.85 & 35.90 \\
Qwen3.5-397B-A17B~\cite{qwen2026qwen35}
& 24.74 & 33.60 & 31.38 & 54.05
& 26.08 & 26.00 & 28.31 & 55.00
& 18.21 & 19.81 & 31.25 & 44.67
& 29.31 & 57.14 & 17.29 & 31.20 \\
Qwen3.6-27B~\cite{qwen3.6-27b}
& 15.35 & 32.54 & 15.76 & 51.35
& 16.56 & 23.97 & 17.11 & 55.36
& 11.84 & 14.93 & 15.85 & 36.04
& 16.54 & 53.57 & 12.08 & 50.00 \\
Qwen3.8-27B~\cite{qwen2026qwen38}
& 19.22 & 33.17 & 27.37 & 54.05
& 17.92 & 24.46 & 20.33 & 56.19
& 15.80 & 19.27 & 25.53 & 35.03
& 17.89 & 46.43 & 27.51 & 41.03 \\

\hline
\multicolumn{17}{c}{\color{gray}\emph{Medical MLLMs}} \\

M3D-Phi-3-4B~\cite{bai2024m3d}
& 7.57 & 4.89 & 11.49 & 18.92
& 7.56 & 5.82 & 6.77 & 5.48
& 10.78 & 3.26 & 4.96 & 3.05
& 9.72 & 3.57 & 1.78 & 1.71 \\
RadFM-14B~\cite{wu2025towards}
& 37.47 & 21.54 & 35.98 & 37.84
& 37.99 & 15.77 & 44.35 & 37.38
& 29.20 & 10.18 & 39.88 & 24.37
& 31.85 & 17.86 & 34.59 & 31.20 \\
Hulu-Med-4B~\cite{jiang2025hulu}
& 25.16 & 27.89 & 35.40 & \underline{59.46}
& 20.37 & 22.63 & 28.05 & 44.40
& 23.98 & 15.74 & 34.06 & 30.46
& 21.30 & 32.14 & 39.03 & 31.20 \\
Hulu-Med-7B~\cite{jiang2025hulu}
& 36.20 & 29.43 & 39.03 & 48.65
& 26.19 & 23.83 & 47.86 & 47.50
& 38.96 & 14.65 & 38.98 & 36.04
& 39.75 & \underline{53.57} & \underline{43.49} & 33.76 \\
Hulu-Med-14B~\cite{jiang2025hulu}
& 26.86 & 29.29 & 30.97 & 40.54
& 22.71 & \underline{25.30} & 32.11 & 46.19
& 23.63 & 16.01 & 34.11 & 29.95
& 26.72 & 42.86 & 36.82 & 30.77 \\
Hulu-Med-32B~\cite{jiang2025hulu}
& 22.66 & 31.69 & 31.11 & 48.65
& 21.34 & \textbf{26.63} & 26.63 & 47.98
& 14.88 & 16.55 & 30.00 & \underline{36.55}
& 23.59 & 42.86 & 33.29 & 43.59 \\
Hulu-Med-235B~\cite{jiang2025hulu}
& 20.07 & \underline{33.91} & 27.05 & 54.05
& 21.17 & \textbf{26.63} & 19.11 & 52.98
& 15.98 & \underline{20.08} & 26.39 & 35.53
& 19.80 & \textbf{60.71} & 23.29 & 45.73 \\
HealthGPT-Pro-4B~\cite{pmlr-v267-lin25n}
& 13.58 & 28.66 & 29.91 & 54.05
& 14.67 & 21.02 & 13.02 & 47.26
& 12.29 & 14.65 & 14.01 & 29.44
& 8.92 & 39.29 & 10.66 & \underline{46.58} \\
HealthGPT-Pro-8B~\cite{pmlr-v267-lin25n}
& 12.68 & 28.83 & 27.59 & 51.35
& 13.86 & 23.13 & 10.87 & 45.12
& 13.25 & 15.33 & 12.09 & 32.99
& 7.66 & 32.14 & 8.96 & 40.17 \\
Lingshu-7B~\cite{xu2026lingshu}
& 19.87 & 24.60 & 23.52 & 37.84
& 13.22 & 17.80 & 20.28 & 38.57
& 32.43 & 12.48 & 13.87 & 35.03
& 21.66 & 39.29 & 23.70 & 41.45 \\
Lingshu-32B~\cite{xu2026lingshu}
& 32.47 & 28.43 & 27.47 & 37.84
& 28.01 & 22.85 & 34.65 & 43.21
& 36.86 & 14.25 & 30.81 & 31.98
& 28.02 & \underline{53.57} & 40.79 & \underline{46.58} \\
MedGemma-1.5-4B-IT~\cite{sellergren2026medgemma15}
& \underline{46.05} & 25.17 & 18.29 & 18.92
& \underline{52.59} & 19.90 & 44.11 & 38.69
& \underline{40.31} & 14.79 & 45.26 & 27.41
& \underline{48.68} & 42.86 & 35.96 & 38.46 \\
MedGemma-27B-IT~\cite{sellergren2026open}
& 40.79 & 27.06 & \underline{42.77} & 37.84
& 39.86 & 21.79 & \underline{48.64} & 41.90
& 33.15 & 13.70 & 43.41 & 32.49
& \textbf{48.87} & 39.29 & 38.87 & 40.17 \\
ClinFusion-8B~\cite{yuan2026clinfusion}
& 19.19 & 27.60 & 25.67 & 48.65
& 22.93 & 21.37 & 15.74 & 41.43
& 13.03 & 18.05 & 29.82 & 35.53
& 17.38 & 35.71 & 18.50 & 35.04 \\
ClinFusion-32B~\cite{yuan2026clinfusion}
& 19.50 & 29.60 & 28.47 & 48.65
& 21.19 & 22.28 & 17.97 & 45.83
& 14.99 & 18.86 & 28.57 & 36.04
& 15.00 & 35.71 & 20.38 & 40.60 \\
Merlin~\cite{blankemeier2026merlin}
& 6.25 & 4.86 & 5.59 & 13.51
& 6.30 & 2.66 & 7.34 & 9.76
& 5.31 & 3.80 & 7.85 & 4.57
& 5.33 & 0.00 & 3.89 & 3.42 \\
ReMIND-IT~\cite{lteif2026vision}
& 41.89 & 32.23 & 38.36 & 56.76
& 48.51 & 24.67 & 43.64 & \underline{53.45}
& 26.99 & 16.42 & \underline{51.15} & \textbf{40.10}
& 30.17 & 39.29 & 36.41 & 40.60 \\

\rowcolor{cyan!10}
\textbf{OmniMR (Ours)}  & \textbf{55.87} & \textbf{35.09} & \textbf{68.19} & \textbf{67.57} & \textbf{59.08} & 23.41 & \textbf{59.41} & \textbf{57.14} & \textbf{45.11} & \textbf{21.98} & \textbf{55.85} & 36.04 & 46.47 & 50.00 & \textbf{56.68} & \textbf{60.68} \\
\bottomrule
\end{tabular}%
}
\end{table*}

\subsection{Benchmark Results Analysis}

\noindent\textbf{Proprietary general MLLMs lead overall on MRI VQA.}
Tables~\ref{tab:closed-vqa-results} and~\ref{tab:open-vqa-results} show that GPT-5.6-Sol ranks first among the 25 comparison models on both closed- and open-ended VQA, with accuracies of 61.98\% and 42.94\%. The advantage of proprietary general MLLMs over open-source general baselines is more pronounced on open-ended VQA.

\noindent\textbf{3D medical MLLMs perform poorly on MRI understanding.}
Table~\ref{tab:open-vqa-results} shows that native 3D MLLMs such as M3D-Phi-3-4B and Merlin perform poorly on OmniMRExam since they are specifically trained for CT images. ReMIND-IT performs better than these CT-oriented models since it is trained on multi-sequence brain MRI.

\noindent\textbf{MLLMs struggle to judge what the MRI evidence supports.}
Table~\ref{tab:closed-vqa-results} shows that 23 of the 25 comparison models score below 50\% on hallucination-oriented questions. GPT-5.6-Sol and ReMIND-IT, the two strongest baselines on closed-ended VQA overall, achieve accuracies of 46.50\% and 32.83\% on these questions, respectively. These results suggest that even models that perform well on MRI VQA have difficulty deciding whether a proposed answer is supported by the available images.

\noindent\textbf{Quantification remains challenging across models.}
On open-ended VQA, all 25 comparison models struggle with quantification, with the highest accuracy reaching only 27.68\% in Table~\ref{tab:open-vqa-results}. This difficulty may reflect MLLMs’ limited spatial understanding of volumetric images. Estimating the size and extent of findings requires understanding physical scales, which remains challenging for current models.

\begin{figure}[t]
    \centering
    \includegraphics[width=\columnwidth]{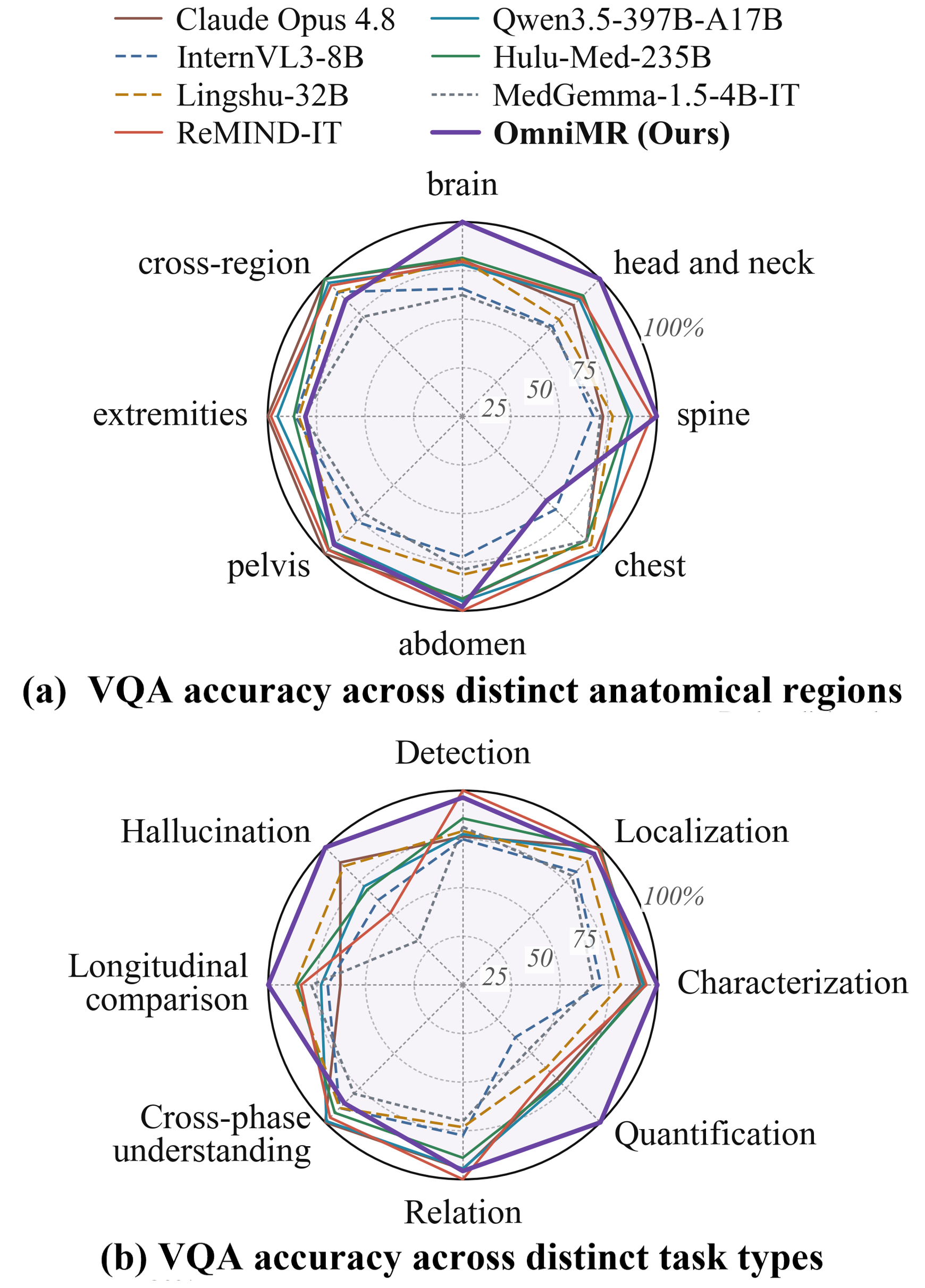}
    \caption{Pooled VQA accuracy by \textbf{(a)} region and \textbf{(b)} question type (100\% = best of eight models on each axis).}
    \label{fig:region-task-performance}
\end{figure}

\noindent\textbf{MLLMs struggle to generalize across anatomical regions.} We investigate region-wise performance gaps. Claude Opus 4.8 achieves 50.85\% accuracy on brain MRI but only 38.98\% on extracranial head and neck MRI and 45.57\% on pelvic MRI. ReMIND-IT shows similar gaps in Fig.~\ref{fig:region-task-performance}(a). These gaps may reflect the scarcity of large-scale, high-quality MRI training datasets covering diverse anatomical regions. Concentrating supervision on examinations from a few regions may limit generalization to others.

\subsection{OmniMR Performance and Efficiency}

\noindent\textbf{Performance on OmniMRExam.}
Table~\ref{tab:closed-vqa-results} shows that OmniMR achieves 67.83\% accuracy on closed-ended VQA, outperforming the best compared method GPT-5.6-Sol by 5.85 percentage points (pp). It also outperforms ReMIND-IT by 7.60 pp. For open-ended VQA, Table~\ref{tab:open-vqa-results} shows that OmniMR achieves the highest ROUGE-L-$\mathrm{F}_1$ of 55.87, exceeding ReMIND-IT by 13.98 points. OmniMR achieves an LLM-judged accuracy of 35.09\%, improving over ReMIND-IT by 2.86 pp but remaining below GPT-5.6-Sol's 42.94\%. For report generation, OmniMR leads on all three metrics in Table~\ref{tab:report-generation-results}.

\noindent\textbf{Effect of visual token merging.}
Table~\ref{tab:token-merging-efficiency} compares OmniMR with and without visual token merging. Token merging significantly reduces prefill latency from 157.88 to 37.93\,ms and inference computation from 106.98 to 38.65~TFLOPs while maintaining comparable VQA accuracy.

\begin{table}[t]
\centering
\caption{Comparison of report generation performance on OmniMRExam using RadGraph, BERTScore, and ROUGE-L. The best and second-best results among medical MLLMs are highlighted in \textbf{bold} and \underline{underlined}, respectively.}
\label{tab:report-generation-results}
\resizebox{0.75\columnwidth}{!}{%
\begin{tabular}{l*{3}{c}}
\toprule
\multirow{2}{*}{\textbf{Model}}
& \multicolumn{3}{c}{\textbf{Report Generation}} \\
\cmidrule(lr){2-4}
& RadGraph & BERTScore & ROUGE-L \\
\hline
\multicolumn{4}{c}{\color{gray}\emph{Proprietary General MLLMs}} \\
Claude Opus 4.8~\cite{anthropic2026opus48} & 12.90 & 82.12 & 13.07 \\
GPT-5.6-Luna~\cite{openai2026gpt56} & 10.87 & 82.77 & 16.07 \\
GPT-5.6-Terra~\cite{openai2026gpt56} & 11.36 & 83.33 & 15.92 \\
GPT-5.6-Sol~\cite{openai2026gpt56} & 11.15 & 83.24 & 15.86 \\

\hline
\multicolumn{4}{c}{\color{gray}\emph{Open-source General MLLMs}} \\
InternVL3-8B~\cite{zhu2025internvl3} & 10.20 & 81.38 & 13.23 \\
Qwen3.5-397B-A17B~\cite{qwen2026qwen35} & 12.16 & 82.91 & 15.98 \\
Qwen3.6-27B~\cite{qwen3.6-27b} & 13.00 & 82.70 & 15.94 \\
Qwen3.8-27B~\cite{qwen2026qwen38} & 12.06 & 83.40 & 16.63 \\

\hline
\multicolumn{4}{c}{\color{gray}\emph{Medical MLLMs}} \\
M3D-Phi-3-4B~\cite{bai2024m3d} & 0.04 & 1.70 & 0.18 \\
RadFM-14B~\cite{wu2025towards} & 4.99 & 79.63 & 9.56 \\
Hulu-Med-4B~\cite{jiang2025hulu} & 11.77 & 82.91 & 15.32 \\
Hulu-Med-7B~\cite{jiang2025hulu} & 12.26 & 83.71 & \underline{17.74} \\
Hulu-Med-14B~\cite{jiang2025hulu} & 8.57 & 83.39 & 16.35 \\
Hulu-Med-32B~\cite{jiang2025hulu} & 9.37 & 83.76 & 15.53 \\
Hulu-Med-235B~\cite{jiang2025hulu} & 9.97 & 82.12 & 13.28 \\
HealthGPT-Pro-4B~\cite{pmlr-v267-lin25n} & 9.90 & 80.63 & 9.47 \\
HealthGPT-Pro-8B~\cite{pmlr-v267-lin25n} & 8.89 & 82.33 & 13.22 \\
Lingshu-7B~\cite{xu2026lingshu} & 8.98 & 83.16 & 16.76 \\
Lingshu-32B~\cite{xu2026lingshu} & 7.77 & 83.01 & 16.28 \\
MedGemma-1.5-4B-IT~\cite{sellergren2026medgemma15} & 8.94 & 82.46 & 12.70 \\
MedGemma-27B-IT~\cite{sellergren2026open} & 11.59 & 82.99 & 16.12 \\
ClinFusion-8B~\cite{yuan2026clinfusion} & 5.85 & 81.73 & 15.28 \\
ClinFusion-32B~\cite{yuan2026clinfusion} & 7.10 & 83.05 & 14.86 \\
Merlin~\cite{blankemeier2026merlin} & 1.63 & 78.99 & 6.18 \\
ReMIND-IT~\cite{lteif2026vision} & \underline{13.17} & \underline{84.44} & 17.23 \\

\rowcolor{cyan!10}
\textbf{OmniMR (Ours)} & \textbf{24.16} & \textbf{85.36} & \textbf{29.14} \\
\bottomrule
\end{tabular}%
}
\end{table}

\begin{table}[t]
\centering
\caption{VQA accuracy and inference efficiency with and without visual token merging on OmniMRExam. Inference TFLOPs are calculated for the full model with the output length fixed at 64 tokens. Prefill latency is measured in milliseconds (ms).}
\label{tab:token-merging-efficiency}
\begingroup
\setlength{\tabcolsep}{1.3pt}
\setlength{\aboverulesep}{1.2pt}
\setlength{\belowrulesep}{1.5pt}
\fontencoding{T1}\fontfamily{ptm}\fontsize{8}{9.2}\selectfont
\newcommand{\effhead}[1]{{\fontsize{7.2}{8}\selectfont #1}}
\resizebox{.9\columnwidth}{!}{%
\begin{tabular}{@{}lcccc@{}}
\toprule
\multirow{2}{*}{\textbf{Variant}} & \multirow{2}{*}{\textbf{VQA Acc. (\%)}} & \multicolumn{3}{c}{\textbf{Inference Efficiency}} \\
\cmidrule(lr){3-5}
& & \effhead{Tokens/vol.} & \effhead{Prefill latency} & \effhead{Infer TFLOPs} \\
\midrule
\shortstack[l]{\textit{w/o} Token Merging} & 51.97 & 512 & 157.88 & 106.98 \\
\rowcolor{cyan!10}\textbf{OmniMR (Ours)} & \textbf{52.55} & 128 & \textbf{37.93} & \textbf{38.65} \\
\bottomrule
\end{tabular}}
\endgroup
\end{table}

\section{Conclusion}
In this paper, we introduce OmniMRExam, a comprehensive benchmark for examination-level MRI interpretation across multiple sequences and seven body regions. Combining public data with multicenter clinical examinations, OmniMRExam provides 8,500 evaluation tasks spanning VQA and report generation, including cross-phase understanding and longitudinal comparison. Systematic evaluations reveal limitations of existing MLLMs in quantitative reasoning, hallucination resistance, and interpretation across anatomical regions. We further propose OmniMR, a 3D MLLM that integrates complementary evidence across MRI sequences and incorporates local visual token merging for efficient examination-level interpretation. Collectively, our benchmark and model provide a foundation for evaluating and advancing comprehensive MRI understanding.

\section*{LLM Usage Statement}
We used Qwen and OpenAI GPT models for question generation, quality checking and evaluation of open-ended VQA as described. OpenAI GPT models were used for manuscript language polishing and to assist with writing code and preparing figures. The authors take full responsibility for the manuscript, the benchmark, and the reported results.
{
    \small
    \bibliographystyle{ieeenat_fullname}
    \bibliography{main}
}

\end{document}